\pdfoutput=1
\documentclass{article}

\usepackage{PRIMEarxiv}

\usepackage[table,xcdraw]{xcolor}
\usepackage[T2A,T1]{fontenc}        
\usepackage[utf8]{inputenc}         
\usepackage[russian,english]{babel} 
\usepackage{libertine}              
\usepackage{microtype}              

\usepackage{amsmath}                
\usepackage{amssymb}                
\usepackage{amsfonts}               
\usepackage{amsthm}                 

\usepackage{graphicx}               
\usepackage{geometry}               
\usepackage{booktabs}               
\usepackage{multirow}               
\usepackage{makecell}               
\usepackage{placeins}               
\usepackage{fancyhdr}               

\usepackage{hyperref}               
\usepackage{url}                    
\usepackage{textcomp}               
\usepackage{gensymb}                
\usepackage{nicefrac}               
\usepackage{orcidlink}

\title{Vision Transformer-Based Hand Gesture Classification using Surface Electromyography Signals and Time-Frequency Analysis}

\author{
  Muhammet Cagri Yeke \orcidlink{0009-0002-6896-1724} \\
  Department of Biotechnology and Bioengineering\\
  Izmir Institute of Technology\\
  Urla, Izmir, Turkey \\
  \texttt{muhammetyeke@iyte.edu.tr} \\
  \And
  Metin Sagik \orcidlink{0000-0003-3237-4536} \\
  Department of Electrical and Electronics Engineering \\
  Izmir Institute of Technology \\
  Urla, Izmir, Turkey \\
  \texttt{metinsagik@iyte.edu.tr} \\
  \And
  Abdurrahman Gumus\thanks{Corresponding author.} \orcidlink{0000-0003-2993-5769} \\
  Department of Computer Engineering \\
  Isparta University of Applied Sciences \\
  Isparta, Turkey \\
  \texttt{abdurrahmangumus@isparta.edu.tr} \\
}
\begin{document}
\maketitle

\begin{abstract}
Hand gesture classification is a key technology in human-computer interaction, enabling intuitive communication through natural hand movements. Surface electromyography (sEMG) signals, which capture muscle activity, have gained attention for their ability to detect subtle gestures. In this study, an innovative approach is introduced, combining sEMG signals with advanced time-frequency analysis and vision transformer models to enhance hand gesture classification. A publicly available dataset consisting of four-channel sEMG recordings from 40 subjects performing 10 distinct gestures is utilized. Time-series data are transformed into image-based representations through time-frequency analysis techniques, including Short-Time Fourier Transform (STFT) and Continuous Wavelet Transform (CWT). These transformed images are analyzed using three vision transformer variants: the base Vision Transformer, Swin Transformer, and Multi-Axis Vision Transformer (MaxViT). We evaluate the impact of different time window sizes (250 ms, 500 ms, and 1000 ms) and compare fine-tuning against feature extraction training strategies. Results show that fine-tuned models significantly outperform feature extraction, with the MaxViT model achieving up to 98.40\% accuracy for both STFT and CWT using a 500 ms window. Cross-validation further highlights the robustness of this approach, with MaxViT reaching 98.87\% accuracy across time-frequency analysis methods. These findings demonstrate the potential of combining signal processing with vision transformer models to advance EMG-based gesture recognition, with applications in human-computer interaction and prosthetics. To facilitate further research in this field, the complete source code for this study along with the processed image-based dataset have been made publicly available on GitHub: \url{https://github.com/miralab-ai/vit-emg}.

\end{abstract}


\section{Introduction}

Hand gesture recognition and classification have emerged as groundbreaking technologies in human-computer interaction \cite{Guo2021HumanMachine}. This domain encompasses detecting, interpreting, and categorizing human hand movements and positions, with applications spanning natural user interfaces \cite{Huang_Jaiswal_Rai_2019}, sign language translation \cite{Al-hammadi2020Deep,Sharma2021Vision-based}, virtual and augmented reality \cite{Kim2016Touch,Gupta2019Hand,Verma2022Design}, and robotic control \cite{Simao2019Online,Qi2021Multi-Sensor}.

Various techniques are employed for gesture measurement and analysis. Vision-based methods offer non-invasive spatial information capture \cite{Rautaray2012Vision,Kiliboz2015A,Parvathy2020Development}, while wearable technologies such as data gloves provide precise measurements of finger joint angles and hand orientation \cite{Moin2020A,Byberi2023GloveSense}. Electromyography (EMG) sensors have gained attention for detecting muscle activity associated with hand movements, enabling subtle gesture recognition \cite{Mills2005The,Ibrahim2016Analysis}. This technique is crucial for understanding muscle function and neuromuscular interactions, with ongoing research developing specialized tools to characterize muscle activation patterns from sEMG data \cite{Dotti2024}. Beyond diagnosing conditions like muscular dystrophy, amyotrophic lateral sclerosis, and peripheral nerve disorders \cite{Bora2021Investigation,Bashford2019The,Ullah2020A}, EMG supports personalized treatment planning and disease progression monitoring. In sports science, EMG analyzes muscle performance, prevents injuries, and optimizes athletic training \cite{Liu2019An,Mcmanus2020Analysis}. Recent advances have enhanced EMG applications in human-computer interaction systems \cite{Maity2023}, enabling intuitive control interfaces \cite{Qi2019Intelligent,Zhou2020A} particularly beneficial for prosthetic limbs and assistive robotics requiring precise muscle signal interpretation \cite{Samuel2019Intelligent,Cisnal2021RobHand,Godoy2022On}. EMG's versatility extends to multimodal systems, where it enhances detection of complex motor events such as epileptic seizures when combined with EEG and accelerometers \cite{Zhang2024}.

\subsection{Related Works}
Deep learning techniques have become increasingly important in hand gesture classification. Convolutional Neural Networks (CNNs) and Recurrent Neural Networks (RNNs) excel at automatically extracting features from input data, identifying complex patterns in large datasets and significantly improving classification accuracy for EMG signal analysis. However, accurately identifying muscle activation onset and offset from noisy sEMG data remains challenging \cite{Wang2022}. Performance degradation over time due to electrode shift and signal variability poses significant challenges for long-term applications \cite{Zhanga2025}. High inter-subject variability of sEMG signals presents a major barrier to clinical translation \cite{Lehmler2022}, causing trained classifiers to degrade substantially when applied to new users \cite{Liuvvvv2023}.

Traditional time-frequency analysis methods, such as Wavelet Transform and Short-Time Fourier Transform (STFT), process EMG signals by converting raw data into formats suitable for feature extraction. These methods generate 2D visualizations with time and frequency axes, aiding signal characteristic analysis and gesture distinction.

In 2020, Nahid \textit{et al.} optimized control schemes for the DUFAB Hand prosthetic using sEMG data, transforming signals into images with Continuous Wavelet Transform (CWT) and employing transfer learning with CNN-LSTM architectures to achieve high accuracies (99.72\% and 99.83\%), surpassing traditional methods, especially with AlexNet \cite{9306613}. In 2021, Elbeshbeshy \textit{et al.} explored EMG signal analysis for rehabilitation and motor control, using time-frequency representations and deep learning models to achieve accuracies between 92.71\% and 96.88\% with pre-trained CNNs, demonstrating deep learning's effectiveness for prosthetic and robotic applications \cite{9630815}. In 2022, Ozdemir \textit{et al.} investigated hand gesture classification using sEMG signals and transfer learning with CNNs, collecting 4-channel sEMG data from 30 subjects performing 7 gestures and applying time-frequency analysis (STFT, CWT, HHT) to create time-frequency images for pre-trained CNN classification. The HHT method with ResNet-50 achieved the best average accuracies (93.75\% for SKCV and 94.41\% for LOOCV) \cite{OZDEMIR2022103787}. In 2023, Buelvas \textit{et al.} proposed a method for classifying hand gestures using EMG signals from amputee patients, employing CWT to create scalogram images for CNN training and achieving high accuracy (94.49\% in one-to-one and 85.70\% in all-to-one methodologies) with low computational complexity \cite{10253296}. Also in 2023, Wang \textit{et al.} demonstrated improved myoelectric prosthesis control through visual feedback training, using a CNN-LSTM classifier to verify enhanced sEMG pattern recognition \cite{article2023}. In 2024, Mohapatra \textit{et al.} developed a time-frequency domain deep neural network (TFDDNN) that, coupled with a deep representation learning network (DRLN), achieved 92.73\% and 80.33\% accuracy in multichannel EMG-based gesture recognition across databases. Their system, utilizing CWT-based time-frequency representations, was implemented in a real-time IoT web application \cite{10530084}. In 2025, Lin \textit{et al.} proposed a lightweight approach using handcrafted features and a three-layer MLP neural network, achieving 97.7\% accuracy with low computational overhead, demonstrating the effectiveness of efficient architectures for real-time applications \cite{LIN2025106602}.

\subsection{Literature Gaps}
Despite significant progress in sEMG gesture recognition, several critical gaps remain. First, vision transformers have not been systematically explored for sEMG-based gesture recognition, despite their success in computer vision tasks. While transformers have been applied to various biosignals, their application to sEMG gesture classification remains limited, particularly in image-based representations. Second, there is no comprehensive comparison of different time-frequency analysis methods (STFT vs. CWT) specifically for vision transformer-based sEMG recognition. Existing studies typically focus on a single time-frequency method without systematic evaluation of alternatives. Third, most transformer applications in biosignal analysis focus on sequence-based models rather than vision-based architectures, leaving the potential of vision transformers for sEMG image analysis largely unexplored. Finally, there is a lack of comparative analysis among different vision transformer variants (base Vision Transformer, Swin Transformer, MaxViT) for sEMG gesture recognition, making it difficult to determine which architecture is most suitable for this task.

\subsection{Motivation and Study Outline}
The primary motivation for this work is to bridge the gap between state-of-the-art vision transformer architectures and sEMG-based gesture recognition. While transformers have revolutionized natural language processing and computer vision, their potential for analyzing time-frequency representations of sEMG signals remains underexplored. The selection of transformer-based models is motivated by their growing success in various signal processing domains, where hybrid architectures combining CNNs and vision transformers have proven effective for complex pattern recognition even outside the conventional image domain \cite{Wangaa2023}.

In this work, we address the challenge of accurately recognizing subtle hand gestures from sEMG signals by harnessing modern time-frequency analysis techniques and vision transformer architectures. Raw sEMG time-series data are transformed into image-based representations, enabling advanced deep learning models to capture nuanced temporal and spectral patterns in muscle activity. We utilize an open-source dataset from Ozdemir \textit{et al.} \cite{OZDEMIR2022107921}, which encompasses 40 subjects performing 10 distinct gestures, to systematically examine different time-frequency analysis methods, specifically STFT and CWT, across various time window sizes. We evaluated three prominent vision transformer variants, base Vision Transformer, Swin Transformer, and Multi-Axis Vision Transformer (MaxViT), under both fine-tuning and feature extraction strategies. Through this hybrid approach, we demonstrate how combining time-frequency analysis driven signal processing with state-of-the-art transformer architectures can yield robust and accurate gesture classification.

\subsection{Novelties and Contributions}
This study makes several novel contributions to the field of sEMG-based gesture recognition. First, we present the first systematic comparison of vision transformer architectures (base Vision Transformer, Swin Transformer, MaxViT) for sEMG gesture recognition, providing insights into their relative strengths and limitations. Second, we conduct a comprehensive analysis of time-frequency methods (STFT vs. CWT) specifically for vision transformer-based sEMG recognition, establishing which approach yields superior performance. Third, we demonstrate the effectiveness of image-based sEMG representations combined with vision transformers, offering an alternative to traditional sequence-based deep learning approaches. Finally, we provide reproducible experimental results and benchmarks on a publicly available dataset, facilitating future research and enabling direct performance comparisons. Ultimately, our findings establish a foundational framework for advancing sEMG-based interfaces, highlighting the potential for more intuitive and reliable human-computer interaction and prosthetic control.

The remainder of this paper is organized as follows: Section \ref{sec.2} describes the dataset and outlines the preprocessing steps, including temporal segmentation of sEMG data. Section \ref{sec.2.3} focuses on the time-frequency analysis techniques employed for image-based sEMG analysis, specifically the STFT and CWT methods for generating sEMG images. Section \ref{sec.2.4} introduces the vision transformer models utilized for sEMG-based gesture recognition, including the base Vision Transformer, Swin Transformer, and Multi-Axis Vision Transformer (MaxViT). Section \ref{sec.3} presents the results and provides a detailed discussion of the findings. Finally, Section \ref{sec.4} concludes the paper by summarizing the key contributions and suggesting potential directions for future research.

\section{Methods}\label{sec.2}
\begin{figure}[!ht]
  \centering
  \includegraphics[width=1\linewidth]{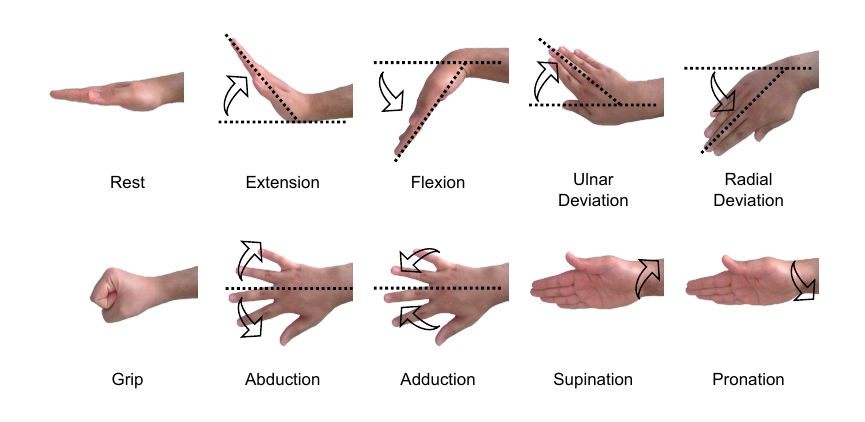}
  \caption{Ten different hand gestures demonstrated in sequence.}
  \label{fig:Vis_Gestures}
\end{figure}

In our research, we utilized the open-source dataset provided by Ozdemir \textit{et al.} \cite{OZDEMIR2022107921}. The dataset consists of 4-channel time-series sEMG signals collected from 40 participants performing 10 different hand gestures (Figure~\ref{fig:Vis_Gestures}). These gestures include rest, extension, flexion, ulnar deviation, radial deviation, grip, abduction, adduction, supination, and pronation, representing a comprehensive set of hand movements relevant for human-computer interaction and prosthetic control applications.

\FloatBarrier

\begin{figure}[!ht]
  \centering
  \includegraphics[width=1\linewidth, height=0.4\textheight]{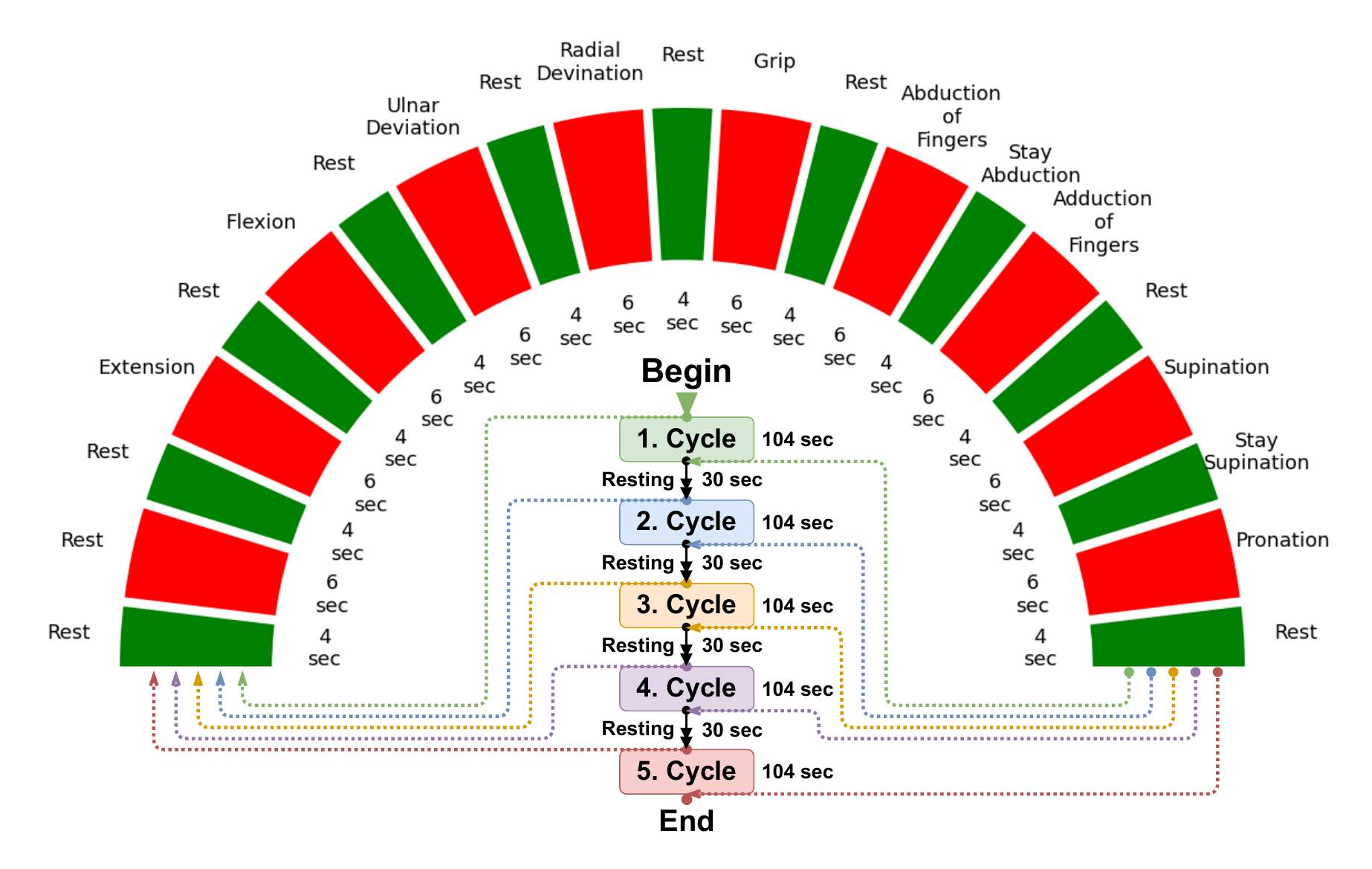}
  \caption{Circular diagram depicting a hand exercise with five 104-second cycles. Each cycle consists of specific movements (rest, extension, flexion, ulnar/radial deviation, grip, finger abduction/adduction, and supination/pronation), alternating between 6-second movements and 4-second rests. A 30-second rest period separates each cycle.}
  \label{fig:Data_Collection}
\end{figure}

The data collection protocol followed a structured exercise routine consisting of five repetitive cycles, as illustrated in Figure~\ref{fig:Data_Collection}. Each cycle lasted 104 seconds and included all ten gestures performed in sequence, with each gesture held for 6 seconds followed by a 4-second rest period. Between cycles, participants rested for 30 seconds to minimize muscle fatigue. This systematic approach ensured consistent and high-quality sEMG recordings across all participants.

\FloatBarrier

The data from each participant was carefully collected using a 4-channel MP36 BIOPAC device with Ag/AgCl surface electrodes placed on specific muscle sites, ensuring high-quality recordings. The signals were sampled at 2 kHz and preprocessed using a sixth-order Butterworth band-pass filter (5-500 Hz) and a second-order notch filter at 50 Hz to remove artifacts and power-line interference \cite{OZDEMIR2022107921}. The dataset is provided in both raw and filtered formats, and includes MATLAB code for automated segmentation of gesture moments from the participant-based recordings.

\subsection{Temporal Segmentation and Windowing}\label{sec.2.2}

We utilized the filtered version of the dataset and implemented the segmentation procedure in Python to extract class-based data from the 40 individual participant recordings. Following the protocol described in \cite{OZDEMIR2022103787}, we focused on 4-second steady-state segments by excluding the initial and final 1-second transition periods from each 6-second gesture recording. This approach ensures that only the stable muscle contraction phases are used for analysis, minimizing the effects of transitional delays between gestures.

The segmented 4-second steady-state sEMG signals were further processed using rectangular sliding windows with lengths of 250, 500, and 1000 ms, and corresponding shifts of 50, 100, and 200 ms, respectively, allowing for overlapping windows to capture temporal dynamics.

\subsection{Time-Frequency Analysis for Image-Based sEMG Analysis}\label{sec.2.3}

Time-frequency analysis methods transform 1D sEMG signals into 2D image representations, enabling the application of vision-based deep learning models. By operating in the joint time-frequency domain, these methods provide detailed representations of signal characteristics, capturing how signal energy is distributed across time and frequency. This transformation is particularly valuable for classification tasks, where time-frequency images serve as inputs for deep learning architectures \cite{doi:10.1142/S012906572150026X, Li2024emg}. 

Among traditional time-frequency analysis methods, STFT and CWT are particularly effective for generating time-frequency images. In this study, we employ both STFT and CWT to create image-based representations of sEMG signals, which are subsequently used to train and evaluate vision transformer models for hand gesture classification. The following subsections provide technical details of STFT and CWT implementations.

\subsubsection{Short-Time Fourier Transform (STFT) for sEMG Image Generation}

STFT is an effective tool for analyzing non-stationary signals, such as sEMG, by providing a time-frequency representation. Mathematically, the STFT is defined as:

\begin{equation}
X(t, \omega) = \int_{-\infty}^{\infty} x(\tau) w(\tau - t) e^{-j \omega \tau} \, d\tau
\end{equation}
where:
\begin{itemize}
  \item \( x(\tau) \) is the signal to be analyzed,
  \item \( w(\tau - t) \) is the window function centered at time \( t \),
  \item \( \omega \) is the angular frequency,
  \item \( j \) is the imaginary unit \( (\sqrt{-1}) \),
  \item \( \tau \) is the integration variable.
\end{itemize}

\begin{figure}[!ht]
  \centering
  \includegraphics[width=1\linewidth]{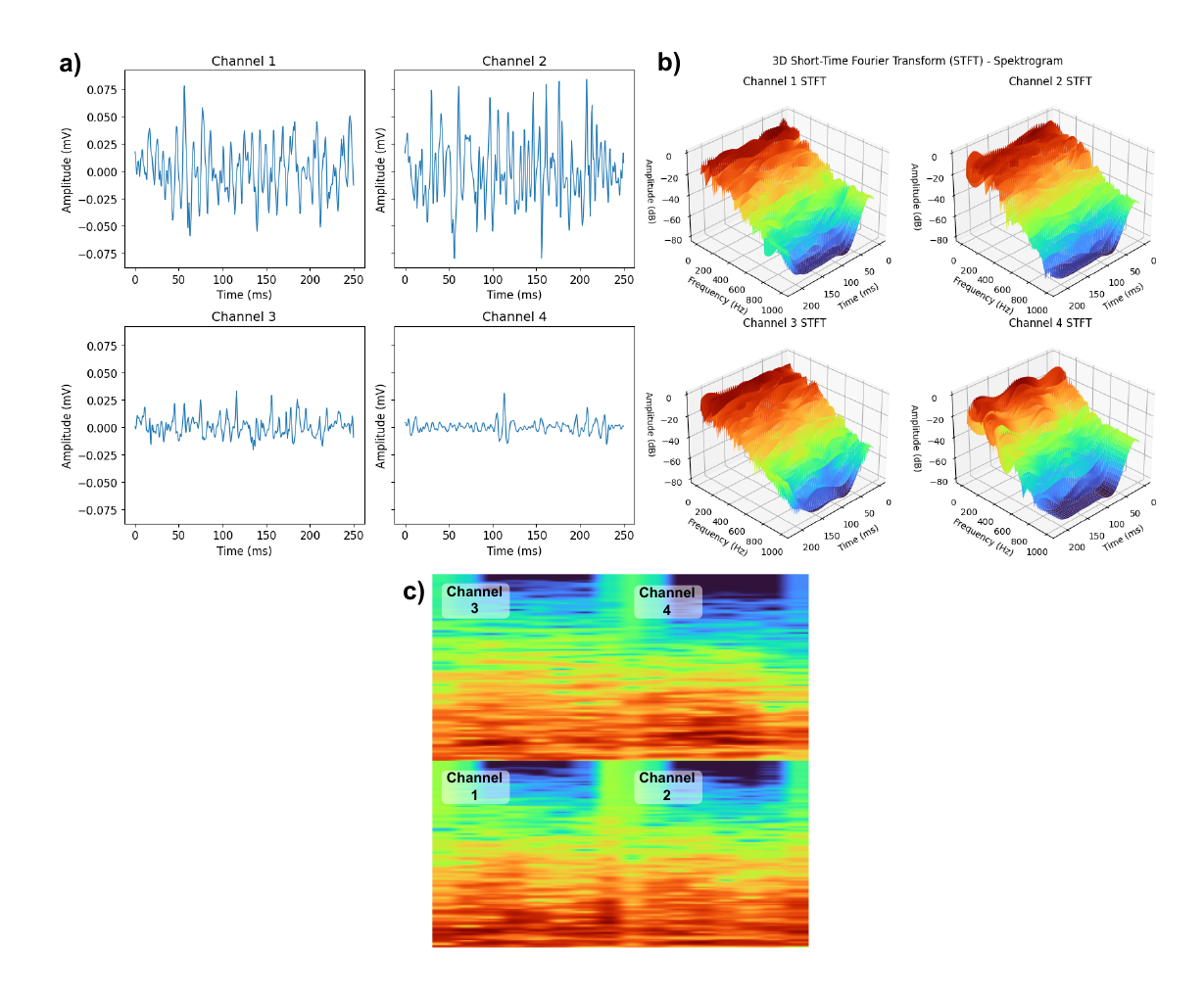}
  \caption{Analysis of sEMG signals recorded from four channels during a resting state over a 250 ms period. (a) Time-domain representation of sEMG signals from four channels, displaying amplitude variations over time for each channel. (b) 3D STFT spectrograms for each channel, illustrating the frequency content of the signals over time. (c) Combined spectrogram view for all channels, providing a comprehensive visualization of frequency distribution and intensity.}
  \label{fig:3.3}
\end{figure}

STFT allows for the examination of the spectral content of a signal as it changes over time by applying the Fourier transform to a sliding window of the signal. This method decomposes a signal into its constituent frequencies at different time points, providing insights into the signal's time-varying characteristics. In practice, STFT is computed by dividing the signal into overlapping segments, applying a window function, and performing the Fourier transform on each segment. For this implementation, we utilized the librosa library \cite{mcfee2015librosa}, a powerful Python package for audio and music signal analysis. This results in a two-dimensional time-frequency representation, which is particularly useful for analyzing non-stationary signals like sEMG. Figure~\ref{fig:3.3} illustrates the time-domain sEMG signals from four channels and their corresponding STFT spectrograms, demonstrating how frequency content evolves over time during a resting state.

\FloatBarrier

\subsubsection{Continuous Wavelet Transform (CWT) for sEMG Image Generation}

In this study, we employed the CWT to generate sEMG images. CWT is an effective tool for analyzing non-stationary signals like sEMG because it provides a time-frequency representation of the signal. Unlike the STFT, which uses a fixed window size, the CWT can adjust its window size to offer better frequency and time localization. This flexibility makes the CWT particularly suitable for sEMG signal analysis, where signal characteristics can change rapidly over time.

To determine the optimal wavelet parameters, we evaluated eight distinct wavelets using the CWT implementation from the PyWavelets library \cite{Lee2019PyWavelets}. The wavelets tested included Bump (bump), Derivative of Gaussian (cgau1), Complex Morlet (cmor), Frequency B-Spline (fbsp), Gaussian (gaus1), Mexican Hat (mexh), Morlet (morl), and Shannon (shan). Each wavelet transform was applied to the downsampled sEMG dataset to generate time-frequency representations, which served as input features for CNN classification. Among the wavelets tested, the Complex Morlet wavelet (cmor) achieved the highest performance across all metrics. This superior performance is likely attributed to cmor's effective balance between time and frequency localization, which is crucial for accurately capturing the characteristics of sEMG signals. Leveraging this optimal parameter, we applied CWT to the entire dataset to produce images, subsequently preparing them for use in various vision transformer models for gesture classification.

\begin{figure}[!ht]
  \centering
  \includegraphics[width=1\linewidth]{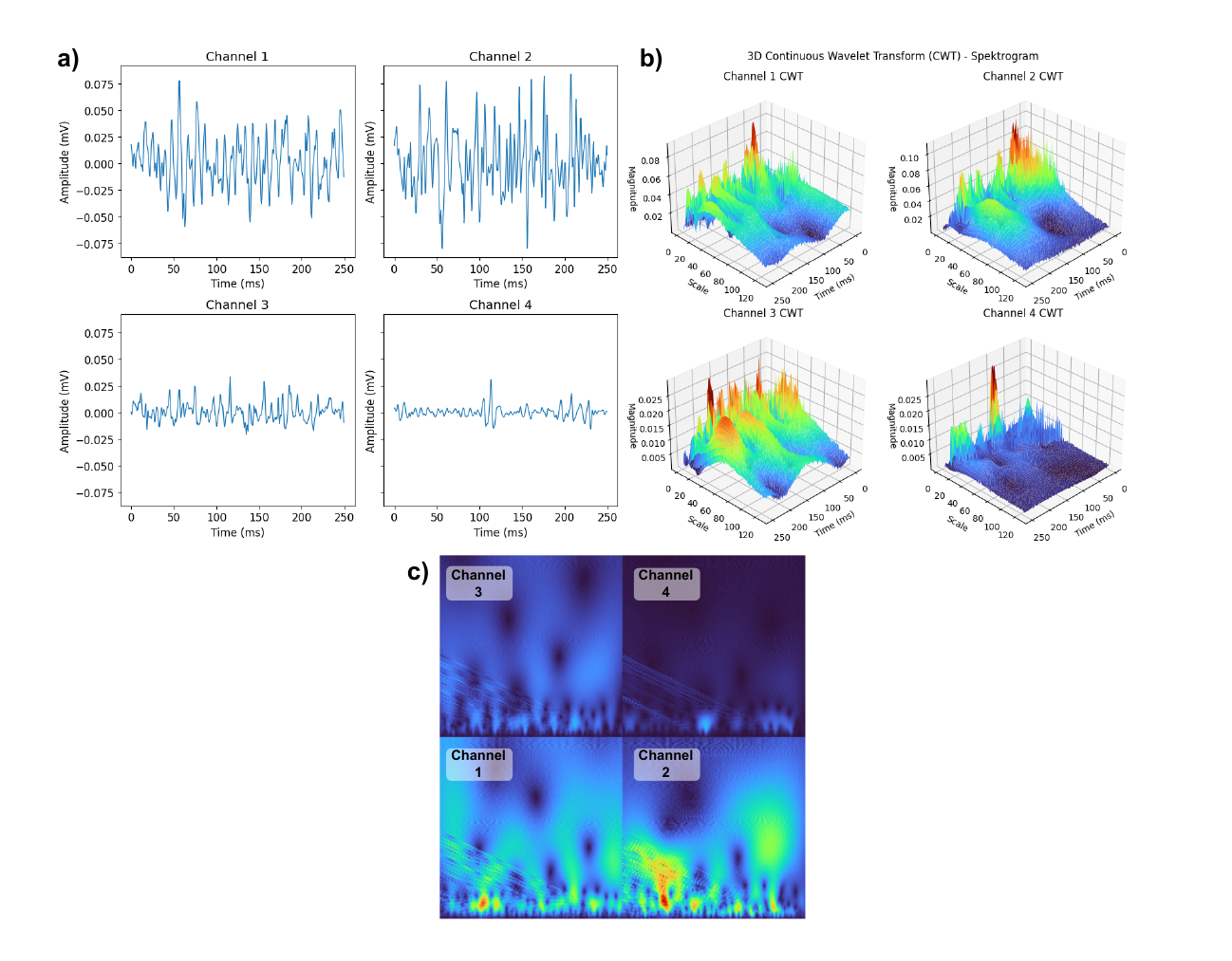}
  \caption{Examination of sEMG signals from four channels during a resting state over a 250 ms period. (a) Time-domain representation of sEMG signals from four channels, highlighting amplitude changes over time for each channel. (b) 3D CWT spectrograms for each channel, depicting the frequency content of the signals over time. (c) Combined CWT spectrogram view for all channels, offering a detailed visualization of frequency distribution and intensity.}
  \label{fig:3.4}
\end{figure}

The Complex Morlet wavelet used in this study is mathematically defined as:
\begin{equation}
\psi(t) = \frac{1}{\sqrt{\pi B}} \exp\left(-\frac{t^2}{B}\right) \exp\left(j 2 \pi C t\right)
\end{equation}
where \( B \) represents the bandwidth and \( C \) denotes the center frequency. The combination of these parameters allows the wavelet to effectively analyze the frequency content of the sEMG signals over time. Figure~\ref{fig:3.4} illustrates the time-domain sEMG signals from four channels and their corresponding CWT spectrograms, demonstrating the multi-resolution time-frequency representation during a resting state.

\FloatBarrier

\subsection{Vision Transformer Models for sEMG-Based Gesture Recognition}\label{sec.2.4}


We explored the use of various vision transformer models to classify sEMG signals, which were converted into image representations via STFT and CWT using different window sizes and overlap ratios. Although transformers were originally developed for natural language processing, they have been successfully adapted for computer vision tasks, including image classification \cite{NIPS2017_3f5ee243,Dosovitskiy2020An, Khan2021Transformers}. More recently, transformer-based architectures have emerged as a state-of-the-art approach specifically within hand gesture recognition, demonstrating strong performance in fusing multi-modal data and enhancing inter-subject model generalization \cite{Xuxuxu2024}. In this study, we specifically evaluated the performance of three state-of-the-art transformer architectures: the base Vision Transformer, Swin Transformer, and MaxViT. 

\subsubsection{Base Vision Transformer}

\begin{figure}[!ht]
  \centering
  \includegraphics[width=1\linewidth]{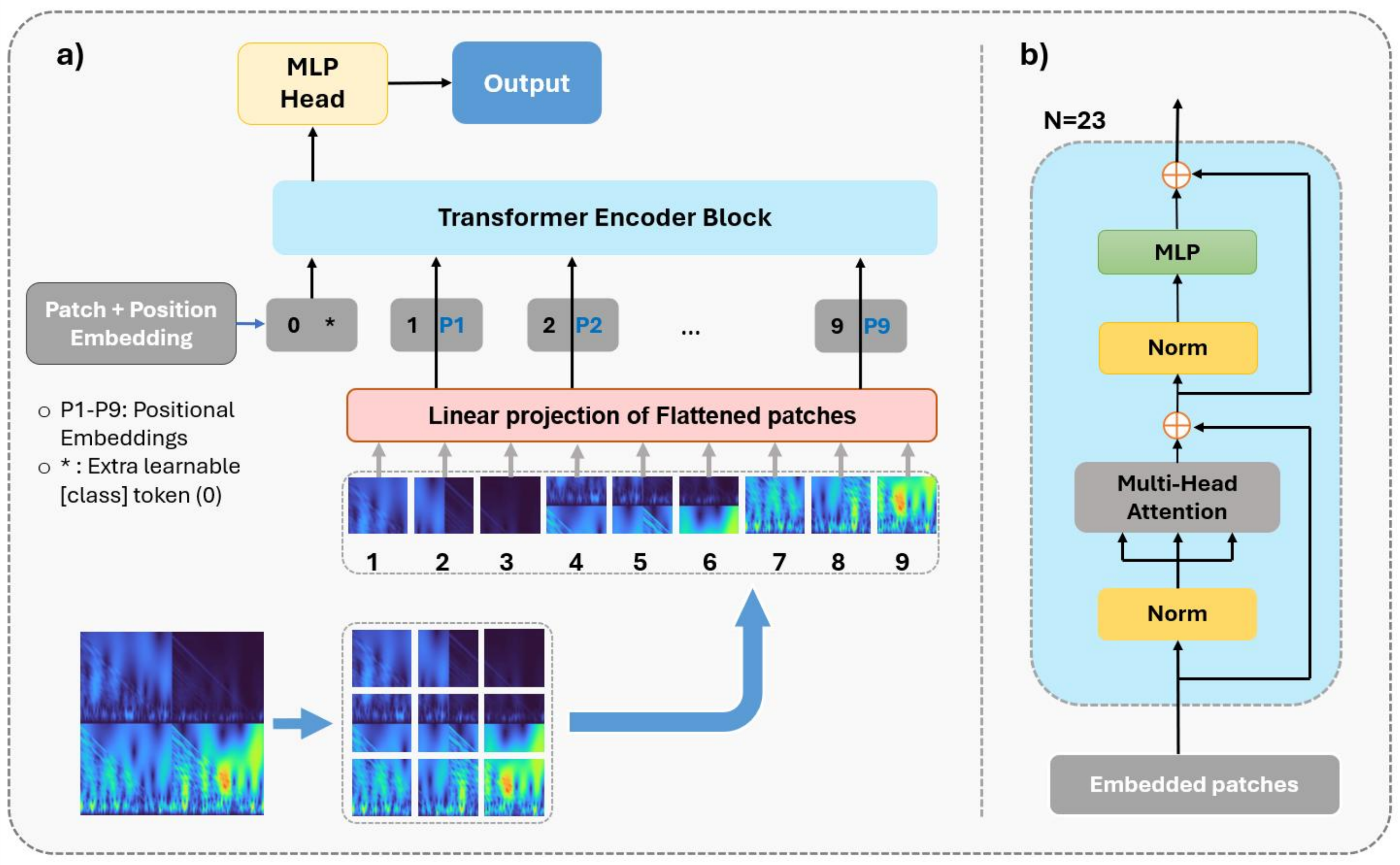}
  \caption{Visualizing vision transformer: a) The architecture of vision transformer, b) Transformer encoder block. The image is divided into patches, each of which is linearly projected and embedded with positional information. These embeddings, along with an extra learnable class token, are processed through a Transformer Encoder Block. The output is then classified by an MLP Head into one of the predefined classes.\cite{Dosovitskiy2020An}}
  \label{fig:vit}
\end{figure}

As illustrated in Figure~\ref{fig:vit}, the base Vision Transformer serves as the initial vision model to extract features from sEMG images for hand gesture recognition. First, each image is resized to 224×224 and split into fixed-size patches \cite{Dosovitskiy2020An}. Each patch is then flattened and projected into a higher-dimensional embedding space through a linear transformation, yielding a sequence of embedded patches. Because the self-attention mechanism is order-agnostic, positional embeddings are added to indicate the spatial location of each patch. These embedded patches and their positional encodings are fed into a series of transformer encoder blocks, each comprising a multi-head self-attention mechanism, a multi-layer perceptron (MLP), and normalization layers. The self-attention mechanism calculates the relationships among all patches, learning dependencies across the entire image to form contextual representations. In the final layer of the vision transformer model, a 768-dimensional feature vector is extracted. This vector is normalized using batch normalization before being passed to the final classification layer, which outputs the predicted class for the hand gesture recognition task.

\FloatBarrier

\subsubsection{Swin Transformer}

\begin{figure}[!ht]
  \centering
  \includegraphics[width=1\linewidth]{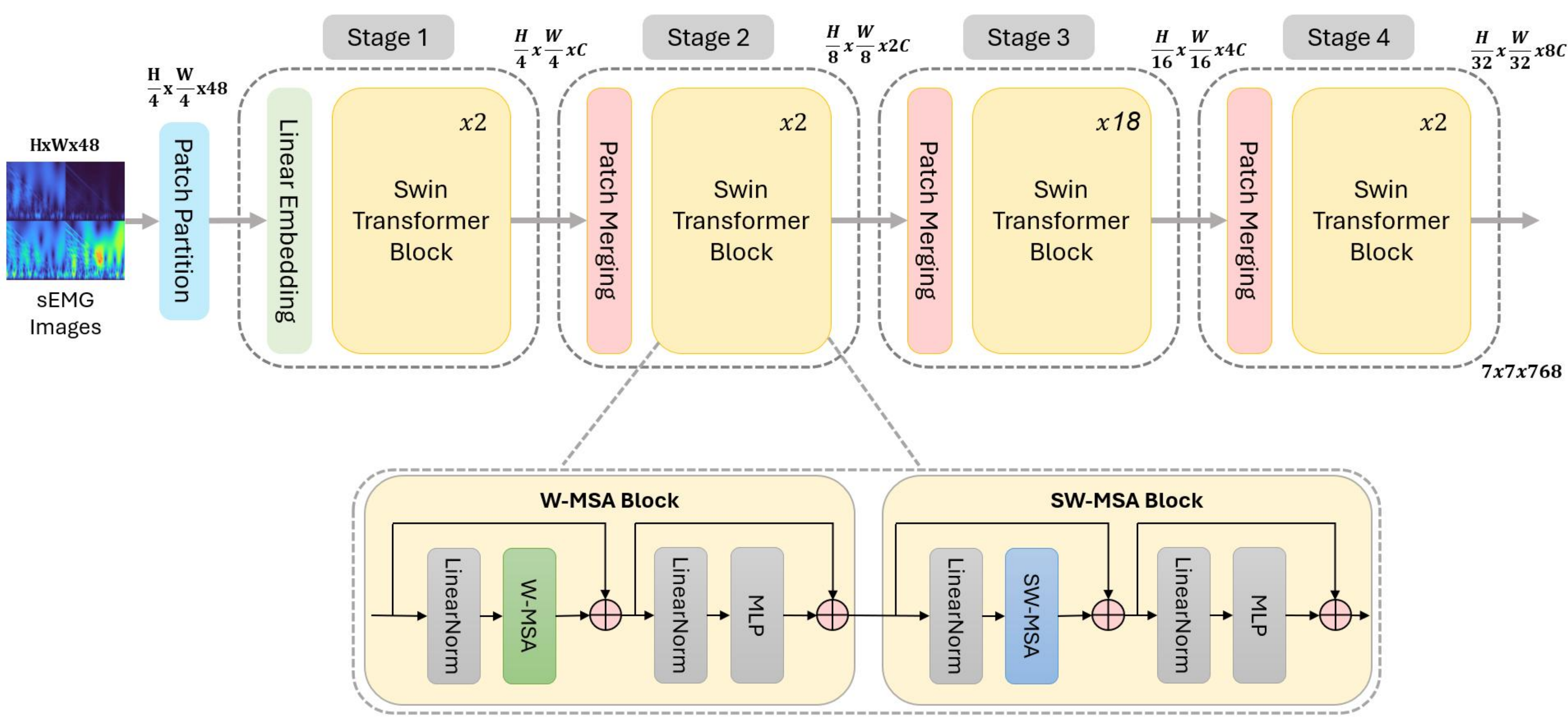}
  \caption{The architecture and block structures of Swin Transformer. Depiction of the Swin Transformer used for image classification, explaining the process of shifted windows and embedded patch processing for feature extraction, as applied to the classification of intricate image data.}
  \label{fig:swin}
\end{figure}

The Swin Transformer is a significant variant of the vision transformer model, using a more flexible window-based attention mechanism. The Swin Transformer stands out as an important member of the vision transformer family with its hierarchical structure and shifted window scheme. This model demonstrates effective performance in various tasks such as image classification \cite{Dosovitskiy2020An,Liu2022Artificial}, object detection \cite{Gong2022Swin}, and image segmentation \cite{cao2022swin}. The distinctive feature of the Swin Transformer is its multi-stage processing structure and its use of different-sized windows at each stage. As seen in Figure~\ref{fig:swin}, the Swin Transformer works in multiple stages, applying attention across windows of different sizes at each stage. The first stage uses small windows, while later stages apply attention with larger windows. The Swin Transformer is hierarchical; the feature map size is reduced while the number of channels increases at each stage, allowing the model to capture detailed information across different scales \cite{Liu2021Swin}. 

\FloatBarrier

The Swin Transformer architecture consists of four fundamental components: patch partition, linear embedding, Swin Transformer blocks, and patch merging. Images are first divided into non-overlapping small patches, and each patch is transformed into an embedding vector through linear transformation. Transformer blocks effectively capture both local and global features by using different-sized windows and shifting these windows. The Swin model divides the image into small windows and applies self-attention within each window. At each stage, windows are shifted to capture broader interactions. This model is particularly effective in learning multi-scale details, and the model reduces feature map size while increasing the number of channels at each stage. This hierarchical structure enables the capture of detailed information at different scales. Features extracted from the final Swin Transformer block are flattened to create a 768-dimensional vector. The normalized features are fed into the classification layer, allowing the model to predict the class of the input image. Crucially, the shifted window mechanism provides linear computational complexity relative to image size, offering a significant efficiency advantage over the quadratic complexity of the standard vision transformer \cite{Liswin2025}.

\subsubsection{Multi-Axis Vision Transformer (MaxViT)}

MaxViT is an innovative hybrid architecture developed by Tu \textit{et al.}, combining CNNs and vision transformer blocks. This model unifies the success of CNNs in learning local features with the ability of the transformer models to capture global relationships under a single framework. The main innovation in this model is the use of multi-axis attention mechanisms \cite{Tu2022MaxViT}. MaxViT can more efficiently capture both small details and large contexts, improving the performance of the model.  This hybrid architecture is designed to leverage the complementary strengths of both models: the robust local feature extraction of CNNs and the global context modeling of transformers. This approach has been validated in other scientific domains, where hybrid models have been shown to outperform their standalone CNN or Transformer counterparts, effectively bridging the gap between fine-grained local analysis and global structural representation \cite{Kaurr2025}.

\begin{figure}[!ht]
  \centering
  \includegraphics[width=1\linewidth]{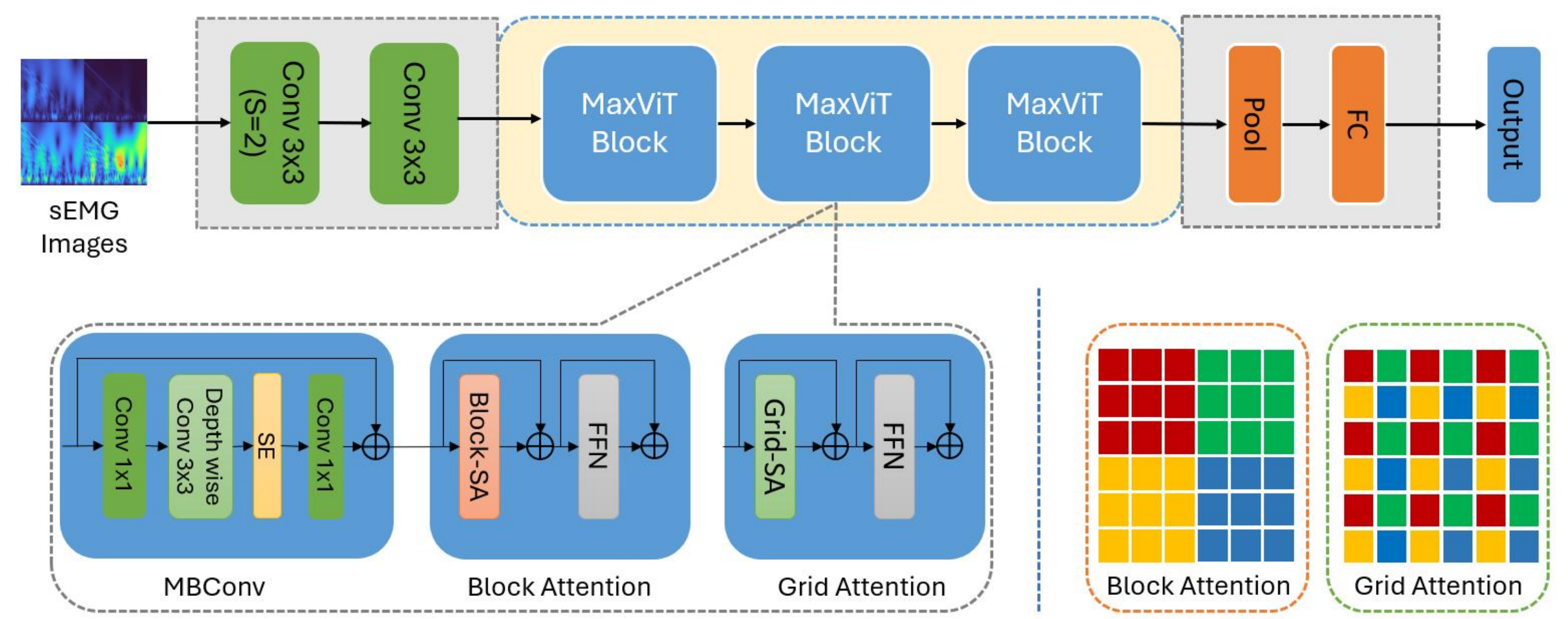}
  \caption{The MaxViT model architecture. sEMG images pass through initial convolutional layers (Conv 3×3) before entering multiple MaxViT blocks, each comprising MBConv modules, Block Self-Attention (Block-SA), Grid Self-Attention (Grid-SA), and Feed-Forward Network (FFN) layers. Block attention processes local regions, while Grid attention captures global context, enabling effective extraction of detailed and global features for accurate gesture classification.}
  \label{fig:maxvit}
\end{figure}

As seen in Figure~\ref{fig:maxvit}, block-based attention structures are used in MaxViT. In the MaxViT architecture, the input image first passes through CNN layers. These layers are particularly effective in capturing small-scale details and local patterns. The subsequent vision transformer blocks learn long-range correlations in the image through self-attention mechanisms. The model utilizes two fundamental attention mechanisms: block self-attention and grid self-attention. The block attention mechanism divides the feature map into small pieces and performs attention calculations within each piece. This ensures the capture and processing of important information within each block. The grid attention mechanism creates an evenly spaced grid on the image and calculates attention in each grid cell. This mechanism is effective in determining large-scale structures and long-distance relationships. The feed-forward network layers following the attention mechanisms further process the extracted features. The global pooling layer reduces feature maps and collects important information, creating a 512-dimensional feature vector. Finally, the extracted features are transferred to the classifier layer, and the model makes the classification.

\FloatBarrier

\subsection{Experimental Details}\label{sec.exp.det.}

The implementation of the base Vision Transformer, MaxViT, and Swin Transformer models was carried out using the PyTorch framework \cite{Paszke2019PyTorch}. The experiments were conducted on a workstation featuring an Intel i5-12600k processor, 64 GB of RAM, and an NVIDIA RTX 3090 Ti GPU with 24 GB of VRAM.

The 1D dataset was transformed into images using two different methods, resulting in the creation of distinct datasets for each method. For each method, three different window sizes (250 ms, 500 ms, and 1000 ms) were applied, leading to the generation of six unique datasets. The choice of window size significantly influenced the number of images generated, thereby affecting the overall size of the datasets. For the 250 ms window size, 152,000 images were generated for each method (STFT and CWT). Similarly, for the 500 ms window size, 72,000 images were created for each method, and for the 1000 ms window size, 32,000 images were generated for each method. These numbers reflect the datasets created independently for STFT and CWT, highlighting the impact of window size on the dataset's scale. 

The generated images were used to train and evaluate vision transformer models, including base Vision Transformer, MaxViT, and Swin Transformer, through two distinct validation techniques: holdout validation and N-fold cross-validation. In the holdout validation approach, each dataset was divided into three subsets with a consistent split ratio of 70\% for training, 15\% for validation, and 15\% for testing. This splitting strategy ensured that the models were trained on a large portion of the data while being evaluated on completely unseen data, providing a reliable measure of their performance. The holdout validation was applied separately for each combination of window sizes and transformation methods (STFT and CWT), allowing for a systematic comparison of different configurations. Once the best-performing model and configuration were identified based on holdout validation, an N-fold cross-validation approach was employed to further assess the robustness of the model. Specifically, a 5-fold cross-validation was conducted on the selected model, using the same window size and transformation method that achieved the highest performance during holdout validation. In this process, the dataset was divided into five equal parts, with four parts used for training and one part for validation in each fold. This procedure was repeated five times, ensuring that each part of the dataset was used for validation exactly once. The combination of holdout validation and N-fold cross-validation ensured a comprehensive evaluation of the vision transformer models. While holdout validation provided a quick and efficient way to compare different configurations, N-fold cross-validation offered a more robust assessment by reducing the risk of overfitting to a specific data split and providing a better estimate of the model's generalization capability.

This study utilized transfer learning to adapt vision transformer models (base Vision Transformer, Swin Transformer, and MaxViT) to the specific dataset. Transfer learning, which leverages pre-trained models trained on large-scale datasets such as ImageNet, was employed through two distinct approaches: feature extraction and fine-tuning \cite{Pan2010A,Zhuang2019A}. This strategy is particularly relevant for sEMG-based neural interfaces, as fine-tuning pre-trained models on small amounts of user-specific data is an effective method for overcoming inter-subject signal variability, enabling faster and more accurate calibration compared to training subject-specific models from scratch \cite{Lehmler2022}. In the feature extraction approach, the pre-trained vision transformer models were used to extract high-level features from the input images. These features, which encapsulate rich representations learned from the pre-training process, were then passed to a custom classification head, typically a fully connected layer, for the final classification task. This method allowed the use of the pre-trained models' knowledge while keeping the computational cost low, as only the classification head was trained on the new dataset. In the fine-tuning approach, the entire model was re-trained on the dataset used in this study. This allowed the models to adapt more effectively to the domain-specific characteristics of the data. Compared to feature extraction, fine-tuning provided superior performance by refining the pre-trained weights to better align with the dataset's unique properties. By combining the strengths of transfer learning with these two approaches, the study demonstrated the adaptability and robustness of vision transformer models. While feature extraction offered a computationally efficient solution, fine-tuning proved to be more effective in achieving higher performance, particularly when the dataset size was sufficient to support this process. 

The impact of these methods and validation strategies on the final model performance is discussed in detail in the section \ref{sec.3}, where their effectiveness is evaluated based on various performance metrics.

\section{Results and Discussion}\label{sec.3}
In this section, we present a detailed analysis of the results from our study on sEMG-based hand gesture recognition using vision transformers. Our experiments were conducted on the 4-channel sEMG dataset from Ozdemir \textit{et al.}, involving 40 participants and 10 distinct hand gestures. The analysis encompasses three different time window sizes (250 ms, 500 ms, and 1000 ms), two time-frequency transformation methods (STFT and CWT), and three vision transformer architectures (base Vision Transformer, Swin Transformer, and MaxViT). This section systematically evaluates the models' classification performance, highlighting the critical impact of training strategies, architectural designs, and preprocessing parameters.

\begin{figure}[!ht]
  \centering
  \includegraphics[width=1\linewidth]{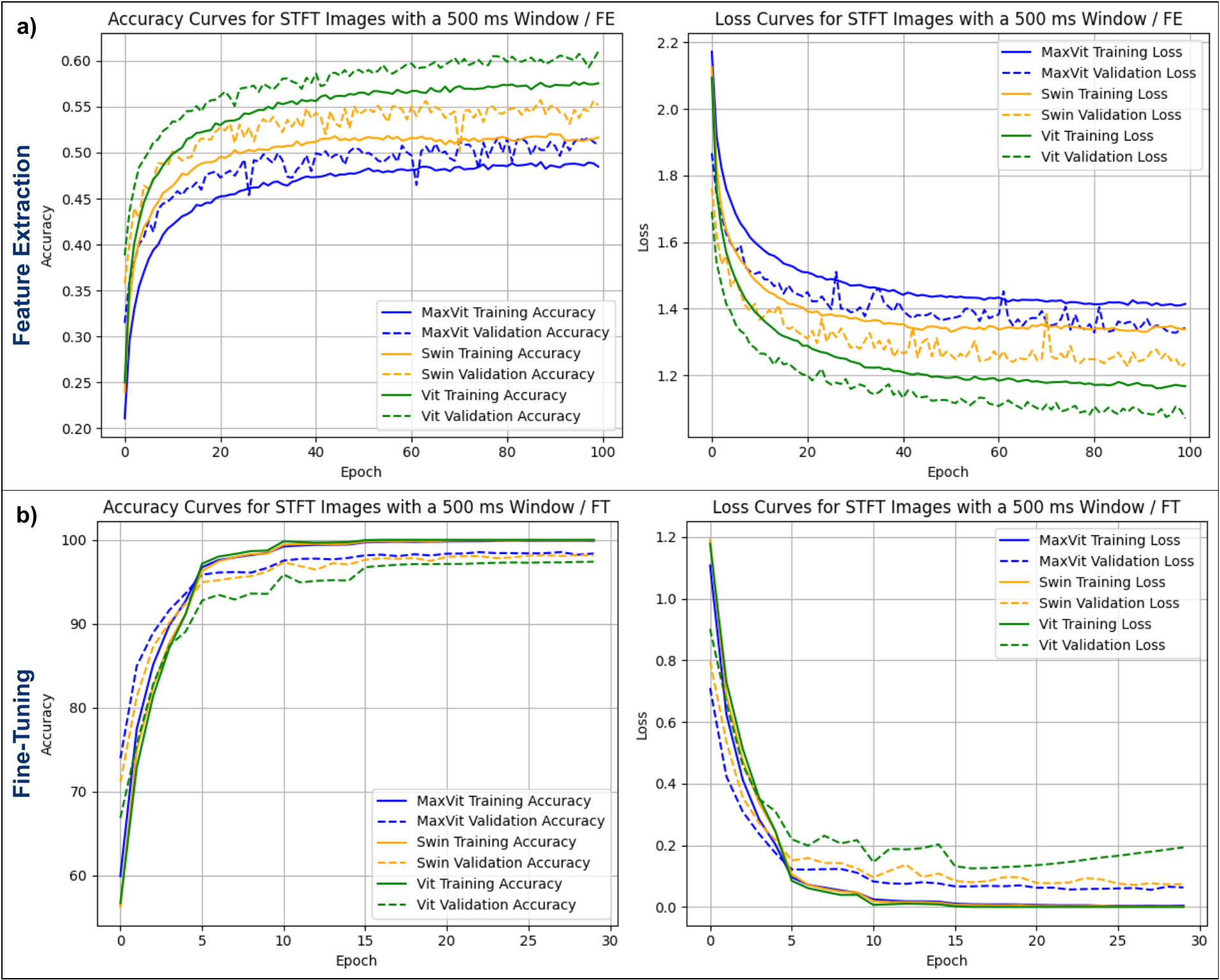}
  \caption{Comparison of training and validation performance for base Vision Transformer, Swin Transformer, and MaxViT models using STFT images created with a window size of 500 ms. a) Shows the graphs obtained when all three models are used as feature extractors. b) Shows the accuracy and loss graphs obtained with fine-tuning for all three models.}
  \label{fig:STFT_Learning_Curves}
\end{figure}

\begin{figure}[!ht]
  \centering
  \includegraphics[width=1\linewidth]{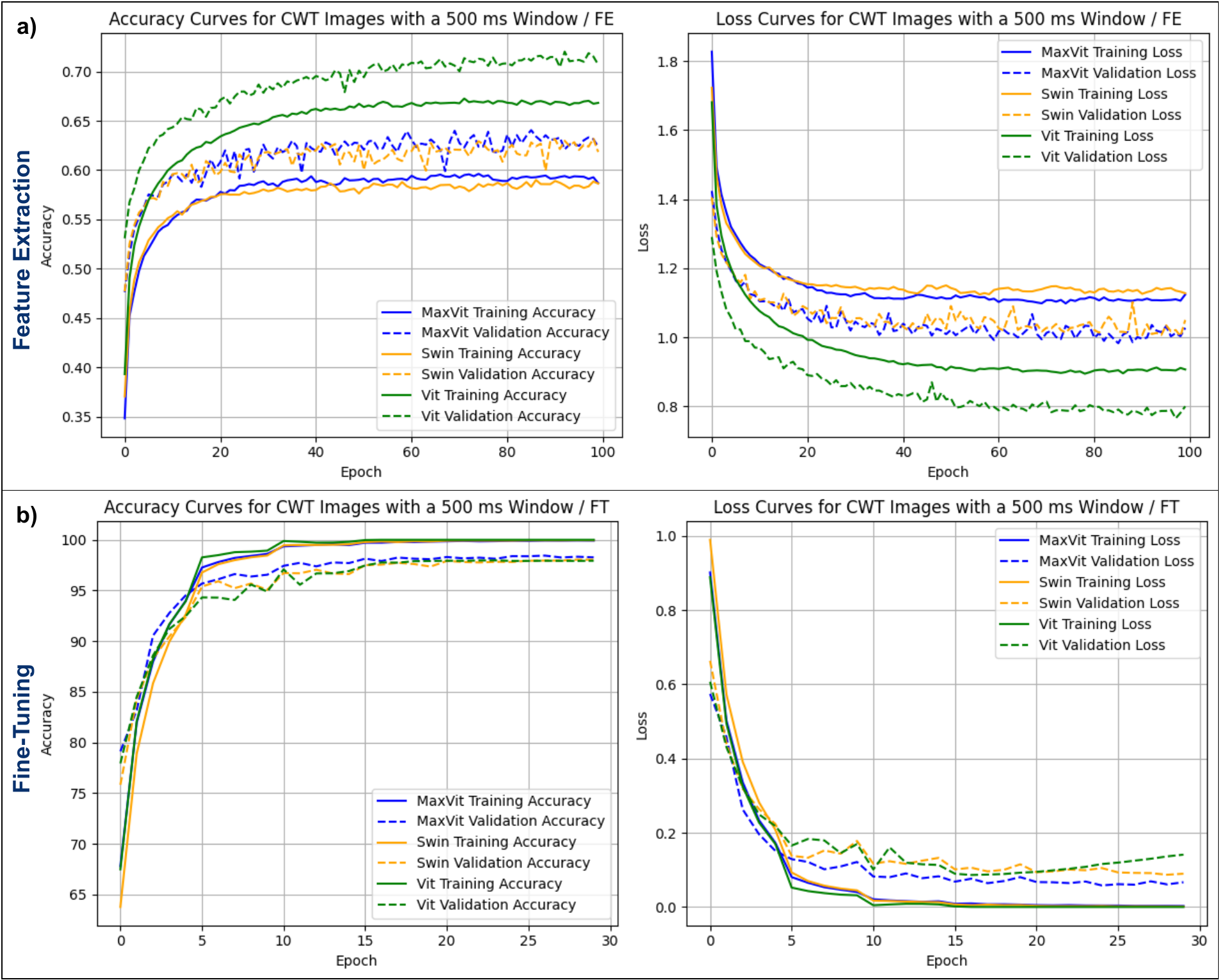}
  \caption{Comparison of training and validation performance for MaxViT, Swin Transformer, and base Vision Transformer models using CWT images created with a window size of 500 ms. a) Shows the graphs obtained when all three models are used as feature extractors. b) Shows the accuracy and loss graphs obtained with fine-tuning for all three models.}
  \label{fig:CWT_Learning_Curves}
\end{figure}

The most decisive factor influencing performance was the chosen training strategy. As illustrated by the learning curves in Figure~\ref{fig:STFT_Learning_Curves} (STFT) and Figure~\ref{fig:CWT_Learning_Curves} (CWT), there is a stark and consistent divide between the feature extraction and fine-tuning methods. Under the feature extraction paradigm (top rows of figures), all models struggled, exhibiting low validation accuracies that plateaued well below 75\% and were often noisy. For instance, with a 500 ms window, MaxViT's accuracy with STFT images peaked at only 52.58\%, as quantified in Table~\ref{tab:Performance_Metrics}. In contrast, the fine-tuning approach (bottom rows of figures) yielded transformative results. All models achieved near-perfect training and validation accuracies, rapidly converging above 95\% within the first 15 epochs, accompanied by a swift drop in loss values to near-zero. This demonstrates that for sEMG-based image representations, leveraging the full expressive capacity of the transformer architecture through end-to-end fine-tuning is not just beneficial, but essential.

\FloatBarrier

\FloatBarrier

Within the superior fine-tuning paradigm, architectural differences became apparent. Table~\ref{tab:Performance_Metrics} provides a comprehensive quantitative comparison, showing that MaxViT consistently emerged as the top-performing model, achieving a peak accuracy of 98.40\% with a 500 ms window for CWT images. Swin Transformer was a close competitor, reaching 98.00\%, while the base Vision Transformer, although still highly effective at 97.90\%, lagged slightly behind. This performance hierarchy can be attributed to their designs. MaxViT's hybrid architecture, combining local feature extraction from convolutional blocks with the global context modeling of transformers, is exceptionally well-suited for capturing the intricate spatial and temporal patterns in sEMG spectrograms. Swin Transformer's hierarchical, windowed attention mechanism also proved highly effective, while the base Vision Transformer's reliance on pure global attention, though powerful, may lack the nuanced local feature representation that gives MaxViT and Swin Transformer an edge in this fine-grained task.
\begin{table*}[!ht]
\caption{Holdout validation performance comparison of MaxViT, Swin Transformer, and base Vision Transformer models trained with feature extraction and fine-tuning methods using CWT and STFT images. Metrics reported include accuracy, precision, recall, and F1 score across varying window sizes (250 ms, 500 ms, and 1000 ms).}
\begin{center}
\label{tab:Performance_Metrics}
\resizebox{\textwidth}{!}{%
\begin{tabular}{c|c|c|cccc|cccc}
\hline
                                  &                                  &                                                                                         & \multicolumn{4}{c|}{\textbf{Feature Extraction}}                                                                                   & \multicolumn{4}{c}{\textbf{Fine   Tuning}}                                                                                        \\
\multirow{-2}{*}{\textbf{Method}}& \multirow{-2}{*}{\textbf{Model}} & \multirow{-2}{*}{\textbf{\begin{tabular}[c]{@{}c@{}}Window\\      Length\end{tabular}}} & \textit{Accuracy}              & \textit{Precision}             & \textit{Recall}                & \textit{F1 Score}              & \textit{Accuracy}              & \textit{Precision}             & \textit{Recall}                & \textit{F1 Score}              \\ \hline
                                  &                                  & 250                                                                                     & 61.65\%                        & 61.97\%                        & 61.65\%                        & 61.64\%                        & 96.90\%                        & 96.90\%                        & 96.90\%                        & 96.90\%                        \\
                                  &                                  & {\color[HTML]{595959} 500}                                                              & {\color[HTML]{595959} 62.40\%} & {\color[HTML]{595959} 60.86\%} & {\color[HTML]{595959} 62.40\%} & {\color[HTML]{595959} 61.19\%} & {\color[HTML]{595959} 98.40\%} & {\color[HTML]{595959} 98.40\%} & {\color[HTML]{595959} 98.40\%} & {\color[HTML]{595959} 98.40\%} \\
                                  & \multirow{-3}{*}{MaxVit}         & 1000                                                                                    & 66.44\%                        & 67.43\%                        & 66.44\%                        & 66.18\%                        & 97.00\%                        & 97.00\%                        & 97.00\%                        & 97.00\%                        \\ \cmidrule{2-11} 
                                  &                                  & 250                                                                                     & 60.36\%                        & 61.02\%                        & 60.36\%                        & 60.12\%                        & 96.70\%                        & 96.70\%                        & 96.70\%                        & 96.70\%                        \\
                                  &                                  & {\color[HTML]{595959} 500}                                                              & {\color[HTML]{595959} 61.40\%} & {\color[HTML]{595959} 61.83\%} & {\color[HTML]{595959} 61.40\%} & {\color[HTML]{595959} 60.65\%} & {\color[HTML]{595959} 98.00\%} & {\color[HTML]{595959} 98.00\%} & {\color[HTML]{595959} 98.00\%} & {\color[HTML]{595959} 98.00\%} \\
                                  & \multirow{-3}{*}{Swin}           & 1000                                                                                    & 65.52\%                        & 66.21\%                        & 65.52\%                        & 64.58\%                        & 97.40\%                        & 97.40\%                        & 97.40\%                        & 97.40\%                        \\ \cmidrule{2-11} 
                                  &                                  & 250                                                                                     & 65.91\%                        & 66.02\%                        & 65.91\%                        & 65.52\%                        & 96.90\%                        & 96.90\%                        & 96.90\%                        & 96.90\%                        \\
                                  &                                  & {\color[HTML]{595959} 500}                                                              & {\color[HTML]{595959} 70.42\%} & {\color[HTML]{595959} 70.16\%} & {\color[HTML]{595959} 70.42\%} & {\color[HTML]{595959} 69.83\%} & {\color[HTML]{595959} 97.90\%} & {\color[HTML]{595959} 97.90\%} & {\color[HTML]{595959} 97.90\%} & {\color[HTML]{595959} 97.90\%} \\
\multirow{-9}{*}{CWT}             & \multirow{-3}{*}{Vit}            & 1000                                                                                    & 73.65\%                        & 73.80\%                        & 73.65\%                        & 73.44\%                        & 97.10\%                        & 97.10\%                        & 97.10\%                        & 97.10\%                        \\ \hline
                                  &                                  & 250                                                                                     & 49.34\%                        & 49.15\%                        & 49.34\%                        & 48.55\%                        & 97.30\%                        & 97.30\%                        & 97.30\%                        & 97.30\%                        \\
                                  &                                  & {\color[HTML]{595959} 500}                                                              & {\color[HTML]{595959} 52.58\%} & {\color[HTML]{595959} 52.96\%} & {\color[HTML]{595959} 52.58\%} & {\color[HTML]{595959} 51.92\%} & {\color[HTML]{595959} 98.40\%} & {\color[HTML]{595959} 98.40\%} & {\color[HTML]{595959} 98.40\%} & {\color[HTML]{595959} 98.40\%} \\
                                  & \multirow{-3}{*}{MaxVit}         & 1000                                                                                    & 54.25\%                        & 56.54\%                        & 54.25\%                        & 54.38\%                        & 97.80\%                        & 97.80\%                        & 97.70\%                        & 97.70\%                        \\ \cmidrule{2-11} 
                                  &                                  & 250                                                                                     & 48.53\%                        & 50.16\%                        & 48.53\%                        & 48.05\%                        & 97.30\%                        & 97.30\%                        & 97.30\%                        & 97.30\%                        \\
                                  &                                  & {\color[HTML]{595959} 500}                                                              & {\color[HTML]{595959} 55.40\%} & {\color[HTML]{595959} 55.72\%} & {\color[HTML]{595959} 55.40\%} & {\color[HTML]{595959} 54.89\%} & {\color[HTML]{595959} 98.40\%} & {\color[HTML]{595959} 98.40\%} & {\color[HTML]{595959} 98.40\%} & {\color[HTML]{595959} 98.40\%} \\
                                  & \multirow{-3}{*}{Swin}           & 1000                                                                                    & 58.50\%                        & 58.40\%                        & 58.50\%                        & 57.81\%                        & 97.60\%                        & 97.60\%                        & 97.60\%                        & 97.60\%                        \\ \cmidrule{2-11} 
                                  &                                  & 250                                                                                     & 57.41\%                        & 57.38\%                        & 57.41\%                        & 56.97\%                        & 94.30\%                        & 94.40\%                        & 94.30\%                        & 94.30\%                        \\
                                  &                                  & {\color[HTML]{595959} 500}                                                              & {\color[HTML]{595959} 60.65\%} & {\color[HTML]{595959} 60.98\%} & {\color[HTML]{595959} 60.65\%} & {\color[HTML]{595959} 60.33\%} & {\color[HTML]{595959} 97.40\%} & {\color[HTML]{595959} 97.40\%} & {\color[HTML]{595959} 97.40\%} & {\color[HTML]{595959} 97.40\%} \\
\multirow{-9}{*}{STFT}             & \multirow{-3}{*}{Vit}            & 1000                                                                                    & 64.17\%                        & 64.86\%                        & 64.17\%                        & 63.95\%                        & 94.70\%                        & 94.70\%                        & 94.70\%                        & 94.70\%                        \\ \hline
\end{tabular}%
}
\end{center}
\end{table*}
\FloatBarrier

\begin{figure}[!ht]
  \centering
  \includegraphics[width=1\linewidth]{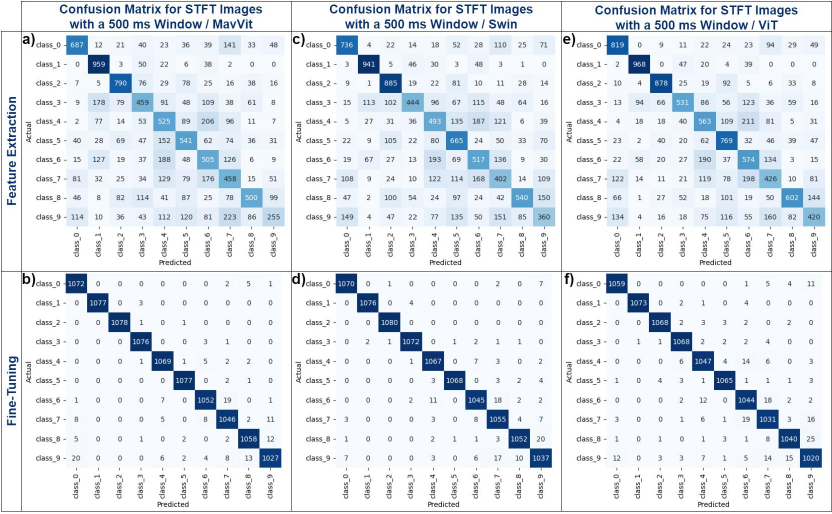}
  \caption{Confusion matrices illustrating the classification performance differences between feature extraction and fine-tuning strategies for MaxViT, Swin Transformer, and base Vision Transformer models using STFT images with a 500 ms window, where class labels are ordered according to the gesture sequence. Feature extraction results are shown in the top row: (a) MaxViT, (c) Swin Transformer, and (e) base Vision Transformer. Fine-tuning results appear in the bottom row: (b) MaxViT, (d) Swin Transformer, and (f) base Vision Transformer. The matrices clearly depict better model performance and fewer misclassifications when employing fine-tuning.}
  \label{fig:STFT_Confusion_Matrices}
\end{figure}

\begin{figure}[!ht]
  \centering
  \includegraphics[width=1\linewidth]{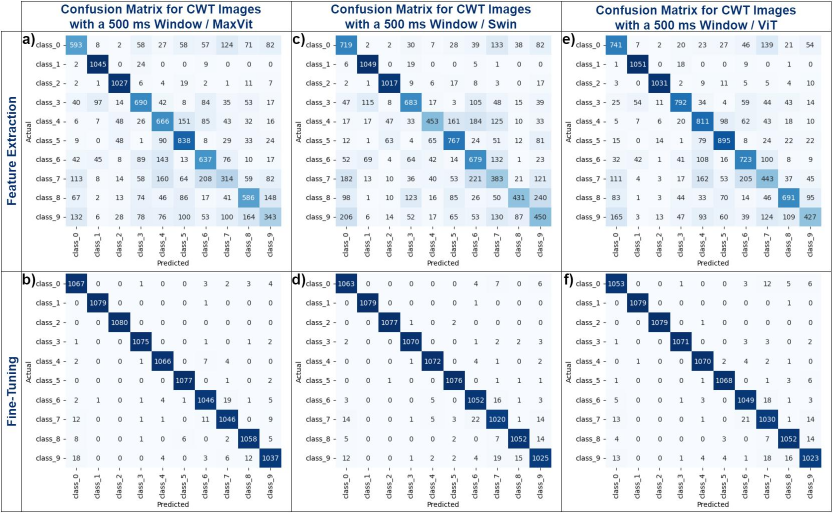}
  \caption{Comparison of classification performance via confusion matrices for MaxViT, Swin Transformer, and base Vision Transformer models using CWT images generated with a window size of 500 ms, where class labels are ordered according to the gesture sequence. The top row shows performance for models trained using feature extraction: (a) MaxViT, (c) Swin Transformer, and (e) base Vision Transformer. The bottom row illustrates performance for fine-tuned models: (b) MaxViT, (d) Swin Transformer, and (f) base Vision Transformer. Each confusion matrix visualizes the distribution of correct classifications along the diagonal and misclassifications off-diagonal, demonstrating improved accuracy and reduced misclassification through fine-tuning.}
  \label{fig:CWT_Confusion_Matrices}
\end{figure}

A granular, class-level analysis using the confusion matrices in Figure~\ref{fig:STFT_Confusion_Matrices} (STFT) and Figure~\ref{fig:CWT_Confusion_Matrices} (CWT) further illuminates these findings. The feature extraction models (top rows) display widespread, almost random misclassifications, confirming their inability to learn discriminative features. The fine-tuned models (bottom rows), however, show near-perfect diagonal dominance. Critically, the few remaining errors are not random but are concentrated between biomechanically related gesture pairs. For instance, minor confusions occur between antagonistic motions like 'Flexion' (Class 3) and 'Extension' (Class 2), or between forearm rotations 'Supination' (Class 9) and 'Pronation' (Class 10). This indicates that the models have successfully learned the primary characteristics of each gesture and are only challenged by the most subtle distinctions in muscle activation patterns. MaxViT's matrices consistently appear the "cleanest," with the fewest and faintest off-diagonal entries, underscoring its superior ability to resolve these highly similar gestures.

\FloatBarrier

\FloatBarrier

The influence of preprocessing parameters, such as window length, was also modulated by the training strategy. As detailed in Table~\ref{tab:Performance_Metrics}, in the feature extraction scenario, longer windows consistently yielded better results (e.g., base Vision Transformer with CWT improved from 65.91\% at 250 ms to 73.65\% at 1000 ms), as they provided a richer temporal context for the fixed feature extractor. In the fine-tuning scenario, however, this dependency was significantly reduced. All models maintained exceptionally high performance across all window lengths, demonstrating that end-to-end training enables the models to effectively extract sufficient information even from shorter signal segments. Both STFT and CWT transformations proved to be viable input representations, with CWT providing a slight performance edge in most fine-tuning configurations.

\begin{figure}[!ht]
  \centering
  \includegraphics[width=1\linewidth, height=0.25\textheight]{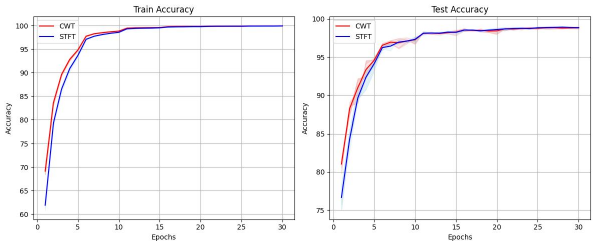}
  \caption{Training (left) and test (right) curves obtained by applying 5-fold cross-validation to the dataset transformed into images using CWT and STFT, with a window size of 500 ms. Solid lines represent the averages of the folds, while the shaded areas indicate the variation across the 5 folds. Results are based on the MaxViT model.}
  \label{fig:Cross_Validation}
\end{figure}

To rigorously validate the generalization capability of our best model, MaxViT, we performed a 5-fold cross-validation. The results, shown in Figure~\ref{fig:Cross_Validation}, demonstrate remarkable stability and robustness. The test accuracy curves for both CWT and STFT are high and stable across all five folds, with very narrow variance bands. The model achieved an average test accuracy of 98.86\% with CWT and 98.87\% with STFT, with a standard deviation of only $\approx$0.12\%. This confirms that the high performance is not an artifact of a favorable data split but is a reliable and generalizable result, and that the model is not prone to overfitting.

\FloatBarrier

Finally, to position our work within the existing literature, we compare our results against previous studies that utilized the same Ozdemir \textit{et al.} dataset in Table~\ref{tab:Literature_Comparison}. Our fine-tuned MaxViT model achieves a state-of-the-art accuracy of 98.87\%, surpassing the highest previously reported results, such as 97.70\% by Lin \textit{et al.} and 96.16\% by Ali \textit{et al.} This significant improvement can be attributed to our methodological choice: while many prior works relied on traditional machine learning, CNNs, or RNNs, our approach is the first to systematically apply and fine-tune modern vision transformer architectures to time-frequency representations of the sEMG data. This comparison unequivocally validates the effectiveness of our proposed method and establishes a new performance benchmark for this widely used dataset.

\begin{table*}[ht]
\caption{Comparative analysis of recent hand gesture classification studies using the Ozdemir \textit{et al.} dataset \cite{OZDEMIR2022103787}, based on their chosen initial dataset version (raw or filtered with 5-500Hz Band-pass \& 50Hz Notch filters), applied preprocessing steps, chosen model, dataset details, validation strategies, and achieved accuracy rates.}
\label{tab:Literature_Comparison}
\resizebox{\textwidth}{!}{%
\begin{tabular}{l|l|l|l|l|l}
\hline
\multicolumn{1}{c|}{\textbf{Study}} &
  \multicolumn{1}{c|}{\textbf{Preprocessing}} &
  \multicolumn{1}{c|}{\textbf{Model}} &
  \multicolumn{1}{c|}{\textbf{Dataset Info}} &
  \multicolumn{1}{c|}{\textbf{Validation Method}} &
  \multicolumn{1}{c}{\textbf{Accuracy}} \\ \hline
\makecell[c]{Ozdemir\\ \textit{et al.} \cite{OZDEMIR2022103787}} &
  \makecell[l]{Filtered dataset chosen. Additional steps:\\ Segmentation, Windowing, Time-frequency\\ image conversion (HHT)} &
  \makecell[l]{ResNet-50 (pre-trained, \\ transfer learning)} &
  \makecell[l]{7 classes,\\ 30 subjects} &
  \makecell[l]{5-fold stratified CV \\ (80/20), LOOCV (30 \\ folds)} &
  \makecell[l]{93.75\% (SKCV), \\ 94.41\% (LOOCV)} \\ \hline
\makecell[c]{Xiong\\ \textit{et al.} \cite{XIONG2023107497}} &
  \makecell[l]{Filtered dataset chosen. Additional steps:\\ Wavelet denoising, Normalization [0,1],\\ Segmentation} &
  GLF-CNN &
  \makecell[l]{10 classes,\\ 40 subjects} &
  \makecell[l]{Trial-based (Trials \\ 1,2,4 / 3,5)} &
  \makecell[l]{88.6\%\\ (250 ms window)} \\ \hline
\makecell[c]{Byeon\\ \textit{et al.} \cite{electronics12204192}} &
  \makecell[l]{Filtered dataset chosen. Additional steps:\\ 13 time-domain features extraction,\\ 2 features combined (WL+EWL)} &
  Bi-LSTM &
  \makecell[l]{10 classes,\\ 40 subjects} &
  Not reported &
  \makecell[l]{65.25\% (WL+EWL \\ features)} \\ \hline
\makecell[c]{Ali\\ \textit{et al.} \cite{ALI2024107649}} &
  \makecell[l]{Filtered dataset chosen. Additional steps:\\ Segmentation (for online dec)} &
  \makecell[l]{ConTraNet (CNN- \\ Transformer)} &
  \makecell[l]{10 classes,\\ 40 subjects} &
  \makecell[l]{5-fold Cross-Subject \\ (32/8 subjects), Stratified\\ k-fold CV (online dec)} &
  \makecell[l]{77.15\% (cross-subject), \\ 96.16\% (online dec)} \\ \hline
\makecell[c]{Chen\\ \textit{et al.} \cite{app132413332}} &
  \makecell[l]{Raw dataset chosen. Additional steps:\\ db7 Wavelet denoising, Normalization [0,1],\\ Segmentation} &
  ANN &
  \makecell[l]{10 classes,\\ 40 subjects} &
  \makecell[l]{Trial-based (Trials \\ 1,2,4 / 3,5)} &
  \makecell[l]{78.23\% \\ (ICC+TD+mDWT)} \\ \hline
\makecell[c]{Mohapatra\\ \textit{et al.} \cite{10530084}} &
  \makecell[l]{Filtered dataset chosen. Additional steps:\\ Segmentation (6s non-overlapping), Channel\\ averaging, CWT (Morlet), TF images} &
  \makecell[l]{DRLN + frozen \\ XceptionNet} &
  \makecell[l]{10 classes,\\ 40 subjects} &
  \makecell[l]{5-fold CV, Holdout \\ (70/30)} &
  \makecell[l]{95.71\% (SDV), 92.73\% \\ (SIV)} \\ \hline
\makecell[c]{Zhang\\ \textit{et al.} \cite{10689531}} &
  \makecell[l]{Raw dataset chosen. Additional steps:\\ DC offset removal, Bandpass (20-450 Hz),\\ Full-wave rectification, Downsampling} &
  \makecell[l]{Nearest-centroid \\ (DBA+DTW)} &
  \makecell[l]{10 classes,\\ 40 subjects} &
  \makecell[l]{Holdout (60/40), 5 \\ trials} &
  \makecell[l]{90.0\% (avg), 91.25\% \\ (peak)} \\ \hline
\makecell[c]{Khorram\\ \textit{et al.} \cite{engproc2024076052}} &
  \makecell[l]{Filtered dataset chosen. Additional steps:\\ Smoothing, Outlier imputation, Detrending,\\ Normalization} &
  \makecell[l]{SFDN+DNN\\ (CNN+LSTM)} &
  \makecell[l]{10 classes,\\ 40 subjects} &
  Not reported &
  96.14\% \\ \hline
\makecell[c]{Rezaee\\ \textit{et al.} \cite{Rezaee2024}} &
  \makecell[l]{Filtered dataset chosen. Additional steps:\\ STFT spectrograms, Resized to 448x448} &
  \makecell[l]{U-Net-MobileNetV2\\ +BiLSTM (Bayesian \\ optimized)} &
  \makecell[l]{10 classes,\\ 40 subjects} &
  \makecell[l]{5-fold CV} &
  88.71\% \\ \hline
\makecell[c]{Lin\\ \textit{et al.} \cite{LIN2025106602}} &
  \makecell[l]{Filtered dataset chosen. Additional steps:\\ Segmentation, Feature extraction (WL,\\ ASM, ASS, AFDF)} &
  MLP &
  \makecell[l]{6 classes,\\ 40 subjects} &
  \makecell[l]{Holdout (70/30), \\ 5 runs} &
  97.70\% \\ \hline
\makecell[c]{\textbf{Our}\\ \textbf{Study}} &
  \makecell[l]{Filtered dataset chosen. Additional steps:\\ STFT and CWT conversion, Multiple\\ window sizes (250, 500, 1000 ms)} &
  \makecell[l]{ViT, Swin Transformer, \\ MaxViT} &
  \makecell[l]{10 classes,\\ 40 subjects} &
  \makecell[l]{Holdout (70/15/15),\\ 5-fold CV} &
  \makecell[l]{98.86\% (MaxViT-CWT), \\ 98.87\% (MaxViT-STFT)} \\ \hline
\end{tabular}
}
\end{table*}
\FloatBarrier

In summary, this study demonstrates the exceptional potential of vision transformers, particularly the hybrid MaxViT architecture, for sEMG-based hand gesture recognition. When combined with an effective fine-tuning strategy and time-frequency image representations, these models provide a robust foundation for developing more accurate and reliable human-machine interfaces for applications in prosthetics, assistive robotics, and natural user interfaces.

\section{Conclusion}\label{sec.4}

This study successfully demonstrated a high-performance framework for sEMG-based hand gesture recognition by synergizing time-frequency signal representations with modern vision transformer architectures. We established that the choice of training strategy is paramount; fine-tuning the entire model unleashes the full potential of architectures like base Vision Transformer, Swin Transformer, and MaxViT, yielding transformative performance gains over conventional feature extraction methods.

Our comparative analysis, based on holdout validation, systematically evaluated three distinct vision transformer architectures. Among them, the MaxViT model consistently emerged as the top performer, achieving a peak accuracy of 98.40\% in holdout validation, closely followed by the Swin Transformer. Building on these findings, we subjected the superior MaxViT model to a more rigorous 5-fold cross-validation to establish a definitive performance benchmark. This final validation confirmed its state-of-the-art capability, yielding an average accuracy of 98.86\% with CWT-based images and 98.87\% with STFT-based images. These results not only underscore the robustness of our framework but also set a new, rigorously validated performance standard for this widely used dataset.

The significance of these findings extends to numerous real-world applications. The near-perfect accuracy achieved in classifying a diverse set of 10 gestures provides a robust foundation for more intuitive and dexterous prosthetic limbs, responsive assistive robots, and immersive virtual reality interfaces. By translating subtle muscle activations into reliable commands, this framework can significantly enhance the quality of interaction and control in human-machine systems.

Looking forward, future research should focus on translating this high offline accuracy into real-world, real-time performance. Key challenges include the optimization of these complex models for deployment on resource-constrained embedded hardware, such as those found in prosthetics. Furthermore, investigating techniques for domain adaptation and online learning could enhance the model's ability to adapt to new users, novel gestures, or dynamic conditions like muscle fatigue, paving the way for truly personalized and adaptive human-machine interfaces.

\section*{Acknowledgments}
The authors would like to express their gratitude to the \textit{Machine Intelligence Research and Applications Laboratory} at Izmir Institute of Technology for their valuable support throughout this study.

\section*{Funding}
No external funding was received for this study.

\section*{Author Contributions}
\begin{itemize}
    \item \textbf{M.C. Yeke}: Conceptualization, Methodology, Software, Validation, Formal Analysis, Investigation, Data Curation, Writing - Original Draft, Visualization.
    \item \textbf{Metin Sagik}: Methodology, Supervision, Resources, Writing - Review \& Editing.
    \item \textbf{Abdurrahman Gumus}: Supervision, Resources, Writing - Review \& Editing.
\end{itemize}

\section*{Data Availability}
The dataset used in this study was shared as open source by Ozdemir \textit{et al.} in 2022 \cite{OZDEMIR2022107921} and has been cited in the manuscript. The code used in this study and the generated image-based dataset will be made available on the GitHub platform: \url{https://github.com/miralab-ai/vit-emg}.

\bibliographystyle{unsrt}  
\bibliography{references}  

\end{document}